\documentclass[10pt,twocolumn,letterpaper]{article}

\usepackage[final]{cvpr}      

\usepackage{multirow}
\usepackage{booktabs}
\usepackage{graphicx}
\usepackage{graphicx}
\usepackage{cuted}
\usepackage{caption}
\usepackage{graphicx}
\usepackage{svg}
\usepackage{subcaption}

\definecolor{cvprblue}{rgb}{0.21,0.49,0.74}
\usepackage[pagebackref,breaklinks,colorlinks,allcolors=cvprblue]{hyperref}

\def\confName{CVPR}
\def\confYear{2027}

\title{DyaGes: A Unified Model for Simultaneous Dyadic Gesture Generation}

\author{
Lanmiao Liu$^{1,2,3}$\; Esam Ghaleb$^{1,2}$\; Asl\i~Özy\"{u}rek$^{1,2}$ and Zerrin Yumak$^{3}$\\
\normalsize$^{1}$Max Planck Institute for Psycholinguistics\;
\normalsize$^{2}$Donders Institute for Brain Cognition and Behaviour\;
\normalsize$^{3}$Utrecht University\\ 
{\tt\small \{lanmiao.liu, esam.ghaleb, asli.ozyurek\}@mpi.nl \;\;z.yumak@uu.nl}
}

\begin{document}
\maketitle
\begin{strip}
    \centering
    \includegraphics[width=1.0\textwidth]{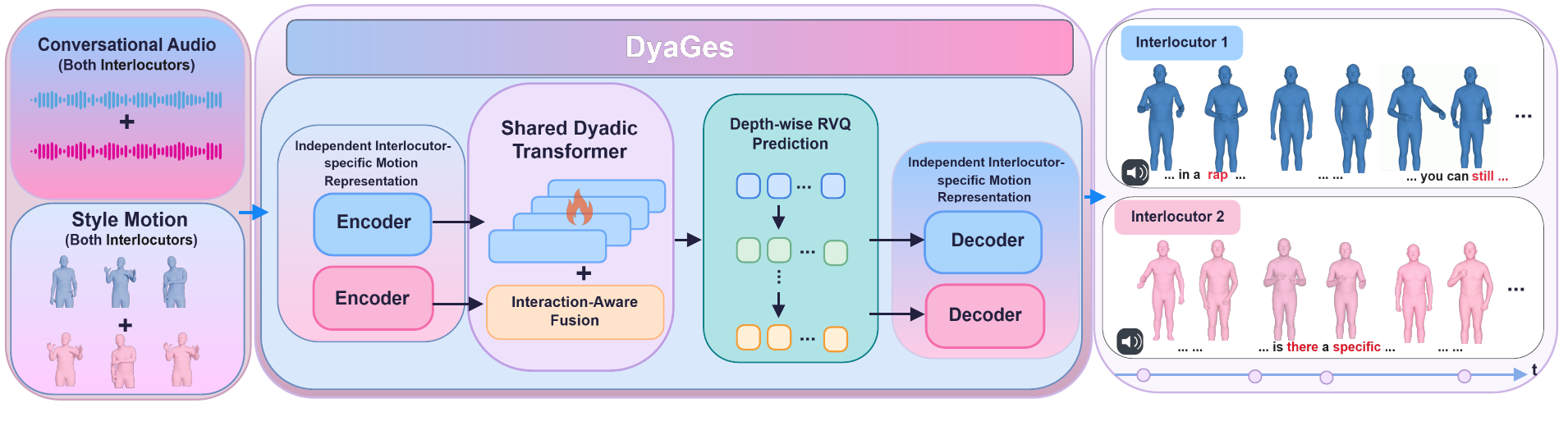}

    \captionsetup{hypcap=false}
    \captionof{figure}{\textbf{DyaGes} jointly generates coordinated hand-body gestures for both interlocutors from conversational audio and style motion references, combining independent motion representations with a shared interaction-aware Transformer and depth-wise RVQ prediction to capture individual motion characteristics and conversational coordination.}

    \captionsetup{hypcap=true}
\end{strip}

\begin{abstract}
Dyadic gesture generation requires jointly synthesizing the motions of two interlocutors while preserving individual motion characteristics and conversational coordination. Although existing speech-driven gesture synthesis methods have achieved realistic single-person motion, many dyadic approaches focus on predicting one participant's motion rather than generating both motion streams together. To address this limitation, we propose DyaGes, a unified two-stage framework that jointly generates coordinated gestures for both interlocutors from conversational audio and their respective style motion references. In the first stage, we independently train two residual vector quantized variational autoencoders (RVQ-VAEs) to learn separate representations of holistic hand-body motion for both interlocutors. In the second stage, a shared dyadic Transformer jointly predicts both motion streams within their respective latent spaces. An interaction-aware fusion module integrates complementary interlocutor-ordered acoustic contexts through successive cross-attention operations to model evolving conversational dependencies. Furthermore, a depth-wise autoregressive RVQ generation mechanism models dependencies across residual quantization levels to progressively refine fine-grained hand-body motion representations while predicting temporal positions within each level in parallel. Differentiable codebook expectations construct continuous motion latents, which are decoded into both interlocutors' motion streams through their corresponding frozen decoders. Extensive experiments and a user study demonstrate that DyaGes outperforms state-of-the-art methods on the Seamless Interaction dataset. The project page, including qualitative results and video demonstrations, is available at \url{https://dyadicgen.github.io/}.
\end{abstract}

\section{Introduction}
\label{sec:intro}

Human conversational gestures emerge from continuous interactions between two interlocutors, where body movements convey communicative intent and respond to conversational context. Recent advances in co-speech gesture generation have enabled realistic motion synthesis from speech signals~\citep{yoon2020speech,zhi2023livelyspeaker,liu2024emage,liu2025semges, liu2025gesturelsm, liu2026semconflow,paar2026duogesture}. However, most existing approaches primarily focus on a single participant\cite{liu2022learning,chen2024diffsheg}, overlooking the reciprocal nature of face-to-face communication. Unlike monadic gesture generation~\cite{fang2026coordspeaker,li2026streamtalk}, dyadic synthesis~\cite{zhang2026vibes,galland2026towards,nagano2026dyaplex,peng2025dualtalk} requires jointly generating two interdependent motion streams while preserving individual motion characteristics and interpersonal coordination. 
Throughout a conversation, both interlocutors alternate between speaking and listening, producing expressive speech-aligned gestures and subtle feedback movements that must be coordinated across participants~\citep{zhang2026embodiedhead,jiang2026super,yi2023generating}. Natural dyadic generation\cite{luo2026omniresponse,chen2026mindflow,zhu2026realdyadic,chen2026human} therefore requires a unified approach that synthesizes both motion streams while accounting for their conversational dependencies.

Existing dyadic gesture generation methods have explored conversational context and cross-participant information to improve motion synthesis~\citep{ng2026sarah,ng2024audio,tran2024dim,mughal2024convofusion,peng2026dyadit}. Nevertheless, several approaches rely on one-way conditioning, where one participant's motion is generated from the observed speech or motion of the other~\citep{ng2023can,tran2024dim}. Such formulations treat one participant as contextual information rather than jointly generating both motion streams. Moreover, independently synthesizing two motion sequences can produce individually plausible gestures without ensuring their temporal coordination during conversational exchanges. These limitations motivate a unified generation framework that models both interlocutors through conversational audio and individual motion priors, without requiring observed motion from either participant as a condition for generating the other.

Joint dyadic gesture generation presents three key challenges. First, \textbf{joint motion generation} requires jointly synthesizing both motion streams within a unified framework while preserving their individual motion characteristics and ensuring coherent interactions. Unlike one-way conditioned generation, both motion streams must be predicted without relying on observed motion from the other participant. Second, \textbf{interaction-aware conditioning} requires incorporating the acoustic information of both interlocutors, whose contributions to gesture generation vary with conversational context. The generation process must account for these complementary acoustic cues to support coordinated movements across both participants. Third, \textbf{fine-grained motion generation} requires representing detailed holistic hand-body movements while enabling efficient temporal prediction. 

To address these challenges, we propose \textbf{DyaGes}, a unified two-stage framework that jointly synthesizes the gestures of Interlocutor 1 and Interlocutor 2 conditioned on conversational audio and their respective style motion references. In the first stage, we independently train two residual vector quantized variational autoencoders (RVQ-VAEs) to learn compact motion representations for both interlocutors. Through temporal compression and hierarchical residual quantization, these models establish separate latent spaces for holistic hand-body motion, establishing independent motion priors for subsequent joint generation.

In the second stage, we develop a \textbf{Unified Interaction-Aware Dyadic Gesture Generator} based on a shared Transformer to predict both motion streams. Style representations extracted from the frozen Stage-1 encoders and masked gesture context provide motion conditioning, while HuBERT extracts acoustic features from both interlocutors. An interaction-aware fusion module integrates complementary interlocutor-ordered acoustic contexts through successive cross-attention operations, allowing the motion representations to capture evolving conversational dependencies without explicit state switching. Furthermore, a \textbf{depth-wise autoregressive RVQ prediction mechanism} progressively captures fine-grained hand-body motion details by modeling dependencies across residual quantization levels while predicting temporal positions within each level in parallel. Differentiable codebook expectations are accumulated into continuous motion latents, which are decoded into both interlocutors' motion streams by their corresponding frozen motion decoders. These components enable unified dyadic gesture generation without requiring ground-truth motion from the target conversation during inference. The main contributions of this work are summarized as follows:
\begin{itemize}
    \item We propose \textbf{DyaGes}, a unified two-stage framework that jointly generates the gestures of both interlocutors from conversational audio and style motion references, moving beyond one-way partner-conditioned generation.

    \item We develop an \textbf{interaction-aware dyadic generation architecture} that combines independent interlocutor-specific motion representations with a shared Transformer and complementary acoustic conditioning to model individual gesture dynamics and conversational dependencies.

    \item We introduce a \textbf{depth-wise autoregressive RVQ generation mechanism} that models dependencies across residual quantization levels for fine-grained hand-body motion synthesis, while enabling parallel temporal prediction and continuous latent construction through differentiable codebook expectations.

\end{itemize}

\section{Related Work}
\label{sec:Related Work}

\paragraph{Holistic Co-Speech Gesture Generation}
Holistic co-speech gesture generation has primarily focused on synthesizing motion for individual participants, rather than jointly generating gestures for two interacting interlocutors. Speech-driven gesture synthesis has advanced through autoregressive models, Transformers, and diffusion-based architectures, improving motion realism, diversity, and speech-motion alignment~\citep{yoon2020speech,alexanderson2023listen,zhi2023livelyspeaker, fu2026mambagesture2,liu2023human}. Recent studies further extend gesture synthesis toward holistic motion involving coordinated body, hand, and facial movements~\citep{liu2024emage,zhang2025semtalk, yu2024signavatars}. For instance, EMAGE~\citep{liu2024emage} introduces masked gesture modeling and compositional motion representations for expressive full-body synthesis, while SemTalk~\citep{zhang2025semtalk} combines rhythmic motion with frame-level semantic emphasis. Other approaches enhance semantic grounding through multimodal alignment, semantic relevance learning, and retrieval-based gesture generation~\citep{zhang2024semantic,liu2025semges,mughal2025retrieving, pang2023bodyformer}. In parallel, vector-quantized representations provide compact motion priors for conditional gesture synthesis~\citep{liu2024emage,liu2025semges,zhang2025semtalk,yin2026pyramotion}. Despite these advances, existing holistic approaches predominantly model coordination across body regions or between speech and individual motion, rather than between conversational participants. In contrast, DyaGes extends holistic hand-body motion generation to dyadic interactions by learning independent motion representations for both interlocutors and jointly synthesizing their gestures within a unified framework.

\paragraph{Generative Methods for Dyadic Interaction Synthesis}
Dyadic gesture generation extends speech-driven motion synthesis by considering the behavioral dependencies between conversational participants. Early approaches primarily focus on listener response generation\cite{ng2022learning}, predicting facial expressions\cite{zhu2025infp,huang2017dyadgan,sun2025beyond} and nonverbal feedback\cite{luo2024reactface} from conversational context~\citep{ng2023can,tran2024dim,mughal2026miburi,chu2026unils}. In particular,~\citep{ng2023can} introduce discrete motion tokens for language-conditioned listener animation, while DIM~\citep{tran2024dim} learns dyadic motion representations through masking and contrastive learning to improve listener behavior generation. More recent methods incorporate richer conversational signals to model interpersonal interactions. ConvoFusion~\citep{mughal2024convofusion} extends multimodal diffusion-based gesture synthesis to conversational settings with controllable conditioning. DyaDiT~\citep{peng2026dyadit} further integrates dyadic audio and motion priors within a diffusion Transformer, with optional partner-motion conditioning for responsive gesture generation. Despite these advances, many existing methods focus on generating one participant's motion rather than jointly synthesizing both. To address this limitation, DyaGes combines independent RVQ motion representations with a shared interaction-aware Transformer and depth-wise RVQ prediction to generate coordinated gestures for both interlocutors.

\section{Methodology}
\label{sec:Methodology}

\subsection{Problem Formulation}

We aim to jointly synthesize the dyadic gestures of both interlocutors conditioned on conversational audio and their respective style motion references. Let $p \in \mathcal{P} = \{s,l\}$ index the two interlocutor motion streams, where $s$ and $l$ denote Interlocutor 1 and Interlocutor 2, respectively. The motion sequence of each participant is denoted as $\mathbf{G}^{p} = \{\mathbf{g}_i^{p}\}_{i=1}^{L} \in \mathbb{R}^{L \times J}$, where $L$ is the sequence length and $J$ represents the dimensionality of the holistic hand-body motion representation. To preserve individual motion characteristics, we independently train two motion reconstruction models $\mathcal{M}_g^{p}$ to learn separate motion representations for both interlocutors. The reconstruction objective is formulated as:
\begin{equation}
\arg\min_{\{\mathcal{M}_g^{p}\}_{p \in \mathcal{P}}}
\sum_{p \in \mathcal{P}}
\left\|
\mathbf{G}^{p} - \mathcal{M}_g^{p}(\mathbf{G}^{p})
\right\|_2^2
\end{equation}
The corresponding motion encoders $\mathcal{E}_m^{p}$ map the motion sequences of both interlocutors into separate latent spaces as $\mathbf{Z}^{p} = \mathcal{E}_m^{p}(\mathbf{G}^{p})$.

Building upon these learned representations, we formulate dyadic gesture synthesis as a joint latent motion generation task. Independent residual vector quantizers $\mathcal{Q}^{p}$ discretize the continuous motion representations $\mathbf{Z}^{p}$ into quantized motion latents $\tilde{\mathbf{Z}}^{p} = \mathcal{Q}^{p}(\mathbf{Z}^{p})$. Given the speech audio sequences $\mathbf{A}^{s}$ and $\mathbf{A}^{l}$, an audio encoder $\mathcal{E}_a$ extracts their corresponding latent features $\mathbf{Z}_a^{p} = \mathcal{E}_a(\mathbf{A}^{p})$. A Transformer-based generator $\mathcal{M}_d$ jointly predicts the motion representations of both interlocutors, conditioned on both audio streams and their respective style motion representations $\mathbf{Z}_{\mathrm{sty}}^{p}$, derived from reference motions using the frozen Stage-1 encoders. The generation objective is formulated as:
\begin{equation}
\resizebox{0.9\columnwidth}{!}{$\displaystyle
\arg\min_{\mathcal{M}_d}
\sum_{p \in \mathcal{P}}
\left\|
\tilde{\mathbf{Z}}^{p}
-
\left[
\mathcal{M}_d
\left(
\mathbf{Z}_a^{s},
\mathbf{Z}_a^{l},
\mathbf{Z}_{\mathrm{sty}}^{s},
\mathbf{Z}_{\mathrm{sty}}^{l}
\right)
\right]^{p}
\right\|_2^2
$}
\end{equation}
where $[\cdot]^{p}$ denotes the predicted motion latent for interlocutor $p$.

\begin{figure*}[t]
    \centering
    \includegraphics[width=1.0\textwidth]{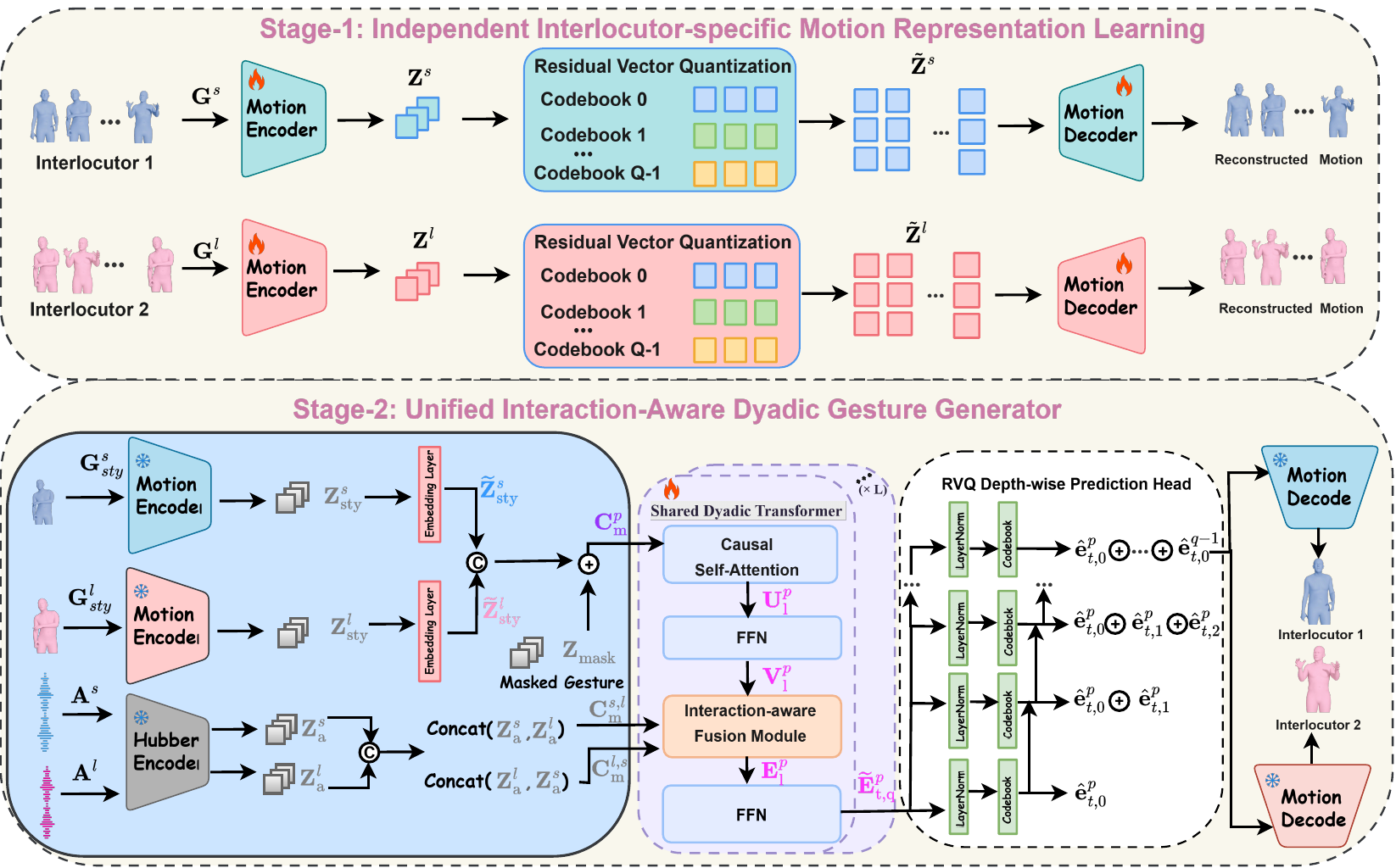}
    \caption{\textbf{Overview of the proposed DyaGes framework.} Our two-stage framework consists of (a) independently trained RVQ-VAEs that learn discrete motion representations for both interlocutors, and (b) a unified dyadic Transformer that incorporates style motion references and masked gesture conditioning while integrating acoustic features from both interlocutors through interaction-aware fusion. A depth-wise autoregressive prediction head constructs continuous motion latents from codebook embeddings, which are decoded into coordinated dyadic gestures.}
    \label{fig:2}
\end{figure*}

\subsection{Stage 1: Independent Interlocutor-specific Motion Representation Learning}

We first learn independent motion representations for both interlocutors to preserve their individual gesture characteristics during joint generation. Conversational gestures exhibit diverse motion dynamics, ranging from expressive hand-body movements to subtle feedback behaviors. Representing both motion streams within a shared quantization space can limit the modeling of less frequent motion patterns. To address this limitation, we independently train two RVQ-VAE models $\mathcal{M}_g^p$ with hierarchical residual vector quantization and temporal compression~\citep{ng2024audio}, as illustrated in Stage 1 of Fig.~\ref{fig:2}. Each model encodes holistic hand-body motion as a unified sequence, preserving spatial and temporal dependencies across body regions.

Given the motion sequence $\mathbf{G}^{p} \in \mathbb{R}^{L \times J}$, a motion encoder $\mathcal{E}_m^{p}$ extracts a temporally compressed latent representation $\mathbf{Z}^{p} = \mathcal{E}_m^{p}(\mathbf{G}^{p})$. The corresponding residual vector quantizer $\mathcal{Q}^{p}$ discretizes these features into $\tilde{\mathbf{Z}}^{p}$. At each quantization level, residual features are mapped to their nearest codebook entries, progressively representing motion patterns at different levels of granularity. A motion decoder $\mathcal{D}_m^{p}$ reconstructs the original sequence as $\hat{\mathbf{G}}^{p} = \mathcal{D}_m^{p}(\tilde{\mathbf{Z}}^{p})$. Each reconstruction model is therefore defined as $\mathcal{M}_g^{p} = \mathcal{D}_m^{p} \circ \mathcal{Q}^{p} \circ \mathcal{E}_m^{p}$, establishing separate motion priors for both interlocutors.

The two motion reconstruction models are trained independently, with the combined objective formulated as:
\begin{multline}
\mathcal{L}_{\mathrm{total}} = \sum_{p \in \mathcal{P}} \Big[
\lambda_{\mathrm{rec}} \mathcal{L}_{\mathrm{rec}}(\mathbf{G}^{p}, \hat{\mathbf{G}}^{p}) \\
+ \lambda_{\mathrm{vel}} \mathcal{L}_{\mathrm{vel}}(\mathbf{G}^{p}, \hat{\mathbf{G}}^{p})
+ \lambda_{\mathrm{vq}} \mathcal{L}_{\mathrm{vq}}(\mathbf{Z}^{p}, \tilde{\mathbf{Z}}^{p})
\Big].
\end{multline}
Here, $\mathcal{L}_{\mathrm{rec}}$ measures reconstruction accuracy, $\mathcal{L}_{\mathrm{vel}}$ enforces temporal motion consistency, and $\mathcal{L}_{\mathrm{vq}}$ regularizes the quantized latent representations~\citep{van2017neural}.

\subsection{Stage 2: Unified Interaction-Aware Dyadic Gesture Generator}

In the second stage, we focus on synthesizing coordinated gestures for Interlocutor 1 and Interlocutor 2 from their respective speech audio and style motion. To this end, we develop a unified Transformer-based generator that captures cross-participant interactions and jointly predicts both motion streams within the separate motion latent spaces established in the first stage.

\subsubsection{Dyadic Audio and Style Motion Conditioning}

As illustrated in the left part of Stage 2 in Fig.~\ref{fig:2}, we construct conditioning representations from the speech audio and reference motions of both interlocutors. To preserve individual motion characteristics, we first encode the style reference motion $\mathbf{G}_{\mathrm{sty}}^{p}$ for each interlocutor $p \in \mathcal{P}=\{s,l\}$. The corresponding frozen Stage-1 motion encoder $\mathcal{E}_m^{p}$ extracts compact latent motion features, which are mapped into the Transformer embedding space through an interlocutor-specific projection $\mathcal{P}_m^{p}$:
\begin{equation}
\tilde{\mathbf{Z}}_{\mathrm{sty}}^{p} = \mathcal{P}_m^{p}\left(\mathcal{E}_m^{p}(\mathbf{G}_{\mathrm{sty}}^{p})\right).
\end{equation}
The resulting style representations of both interlocutors are concatenated and combined with a masked gesture representation $\mathbf{Z}_{\mathrm{mask}}$ to provide motion context for subsequent generation.

For acoustic conditioning, we employ a HuBERT~\cite{hsu2021hubert} encoder $\mathcal{E}_a$ to extract speech features for each interlocutor. The corresponding audio representations are defined as $\mathbf{Z}_a^{p}=\mathcal{E}_a(\mathbf{A}^{p})$, where $\mathbf{A}^{p}$ denotes the speech audio of interlocutor $p$. To distinguish the acoustic contributions of both interlocutors, we organize their audio features into two complementary configurations $(\mathbf{Z}_a^{s},\mathbf{Z}_a^{l})$ and $(\mathbf{Z}_a^{l},\mathbf{Z}_a^{s})$, preserving both interlocutor orderings for subsequent interaction-aware fusion. The motion-conditioning features are incorporated into the token sequence for causal self-attention, while the two audio streams are integrated through an interaction-aware fusion module. During training, independent condition dropout is applied to the acoustic and motion representations to improve the robustness of conditional generation.

\subsubsection{Shared Dyadic Transformer}

To model conversational dependencies, we use a shared dyadic Transformer $\mathcal{T}_{\theta}$ to generate motions for both interlocutors, as shown in Fig.~\ref{fig:2}. For each target interlocutor $p \in \mathcal{P}$, we combine style motion features and masked gesture representations to construct an interlocutor-specific motion context $\mathbf{C}_m^{p}$, which initializes the Transformer input as $\mathbf{H}_0^{p}=\mathbf{C}_m^{p}$. At each layer $\ell$, causal self-attention ($\mathcal{CSA}$) captures dependencies within the motion representations, with the residual update computed as $\mathbf{U}_{\ell}^{p}=\mathbf{H}_{\ell-1}^{p}+\mathcal{CSA}(\mathbf{H}_{\ell-1}^{p})$. A feed-forward network ($\mathcal{FFN}$) further refines these features as $\mathbf{V}_{\ell}^{p}=\mathbf{U}_{\ell}^{p}+\mathcal{FFN}(\mathbf{U}_{\ell}^{p})$, before passing them to the interaction-aware fusion module. Shared parameters enable unified generation, while interlocutor-specific motion contexts preserve individual motion characteristics.

\paragraph{Interaction-Aware Fusion Module}

Dyadic gestures are shaped by the evolving conversational dynamics between interlocutors, requiring the integration of acoustic information from both participants. To capture these dependencies, we introduce an interaction-aware fusion module that incorporates complementary dyadic acoustic contexts into the motion representations. Given the intermediate features $\mathbf{V}_{\ell}^{p}$, we construct two acoustic contexts $\mathbf{C}_a^{s,l}=\operatorname{Concat}(\mathbf{Z}_a^{s},\mathbf{Z}_a^{l})$ and $\mathbf{C}_a^{l,s}=\operatorname{Concat}(\mathbf{Z}_a^{l},\mathbf{Z}_a^{s})$, preserving both interlocutor orderings. As illustrated in Fig.~\ref{fig:3}, the first cross-attention incorporates $\mathbf{C}_a^{s,l}$ as the key-value context:
\begin{equation}
\mathbf{W}_{\ell}^{p} = \mathbf{V}_{\ell}^{p} + \mathcal{CA}_{1}\left(\mathbf{V}_{\ell}^{p},\mathbf{C}_a^{s,l}\right).
\end{equation}
The second cross-attention further integrates the reversed acoustic context $\mathbf{C}_a^{l,s}$:
\begin{equation}
\widetilde{\mathbf{W}}_{\ell}^{p} = \mathbf{W}_{\ell}^{p} + \mathcal{CA}_{2}\left(\mathbf{W}_{\ell}^{p},\mathbf{C}_a^{l,s}\right).
\end{equation}
By integrating complementary interlocutor-ordered acoustic contexts, the module allows both motion streams to account for evolving conversational cues, supporting coordinated gesture generation without explicit state switching.

To capture temporal relationships between motion and audio, we incorporate rotary positional embeddings (RoPE) into the cross-attention operations:
\begin{equation}
\alpha_{ij}^{p} = \operatorname{softmax}_{j}\left(
\frac{(\mathcal{R}_{t_i}\mathbf{q}_i^{p})^{\top}
(\mathcal{R}_{t_j}\mathbf{k}_j^{p})}{\sqrt{d_h}}
\right),
\end{equation}
where $\mathbf{q}_i^{p}$ and $\mathbf{k}_j^{p}$ denote motion queries and acoustic keys, respectively, $d_h$ is the attention head dimension, and $\mathcal{R}_{t}$ represents the rotary transformation at temporal position $t$. The fused representation $\mathbf{E}_{\ell}^{p}=\widetilde{\mathbf{W}}_{\ell}^{p}$ is further refined by a feed-forward network before depth-wise RVQ prediction.

\begin{figure}[t]
    \centering
    \includegraphics[width=0.8\columnwidth]{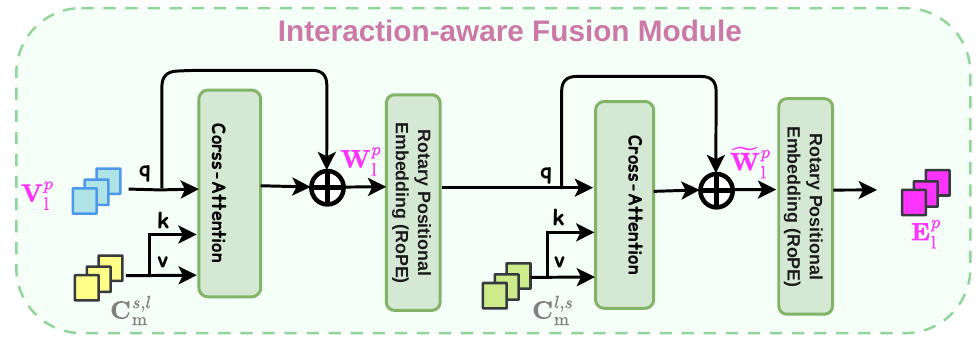}
    \caption{\textbf{Interaction-Aware Fusion Module.} Two successive cross-attention layers fuse complementary interlocutor-ordered acoustic contexts, with RoPE capturing temporal relationships and residual connections facilitating integration.}

\label{fig:3}

    \label{fig:3}
\end{figure}

\subsubsection{Depth-wise Autoregressive RVQ Generation}

Unlike the temporal multi-scale quantization in UniLS~\citep{chu2026unils}, our depth-wise autoregressive prediction head builds on the shared dyadic Transformer to model dependencies across RVQ depths. This progressively captures fine-grained details in the holistic hand-body motion representations of both interlocutors while predicting temporal positions within each level in parallel, as shown in Fig.~\ref{fig:2}. Given the final FFN-refined Transformer feature $\widetilde{\mathbf{E}}_{t,q}^{p}$ at time step $t$ and RVQ depth $q$, an interlocutor-specific prediction head computes the corresponding codebook logits:
\begin{equation}
\boldsymbol{\ell}_{t,q}^{p} = \mathcal{H}_{q}^{p}\left(\widetilde{\mathbf{E}}_{t,q}^{p}\right) \in \mathbb{R}^{K},
\end{equation}
where $\mathcal{H}_{q}^{p}$ consists of layer normalization and a linear projection, and $K$ denotes the codebook size. Generation begins with $T'$ learnable start queries at depth $q=0$, while subsequent depths are conditioned on the accumulated residual embeddings from preceding levels. Rather than selecting discrete codebook entries, we compute the probability-weighted expectation of the frozen codebook embeddings:
\begin{equation}
\hat{\mathbf{e}}_{t,q}^{p} = \sum_{k=1}^{K} \frac{\exp(\ell_{t,q,k}^{p}/\tau)}{\sum_{j=1}^{K}\exp(\ell_{t,q,j}^{p}/\tau)}\,\mathbf{e}_{q,k}^{p},
\end{equation}
where $\mathbf{e}_{q,k}^{p}$ denotes the $k$-th codebook embedding at depth $q$, and $\tau$ controls the sharpness of the predicted distribution. We accumulate the residual embeddings across $Q$ quantization levels to construct the continuous motion latent:
\begin{equation}
\hat{\mathbf{Z}}_{t}^{p} = \sum_{q=0}^{Q-1}\hat{\mathbf{e}}_{t,q}^{p}.
\end{equation}
Both motion streams are optimized against their corresponding quantized Stage-1 latents $\tilde{\mathbf{Z}}^{p}$:
\begin{equation}
\mathcal{L}_{\mathrm{latent}} = \frac{1}{2}\sum_{p\in\mathcal{P}}\operatorname{MSE}\left(\hat{\mathbf{Z}}^{p},\tilde{\mathbf{Z}}^{p}\right).
\end{equation}
During inference, the respective frozen motion decoders reconstruct the generated latents into continuous motions of both interlocutors, expressed as $\hat{\mathbf{G}}^{p}=\mathcal{D}_m^{p}(\hat{\mathbf{Z}}^{p})$.

\section{Experiment}
\label{sec:Experiment}
\subsection{Datasets}

\paragraph{Dataset.}
We conduct our experiments on the Seamless Interaction dataset\cite{agrawal2025seamless}, a large-scale dyadic conversational corpus comprising synchronized speech audio, full-body motion, and facial expressions from both participants. After filtering invalid and corrupted recordings, we select 3,100 clips (approximately 188 hours) following the protocol in \cite{peng2026dyadit} from its naturalistic conversation scenarios, covering diverse and spontaneous exchanges between interlocutors. The curated dataset is divided into training, validation, and test sets with a ratio of 8:1:1, respectively. These recordings provide rich conversational contexts for learning individual motion patterns and inter-participant coordination.

\paragraph{Implementation Details.}
The details of the model training are provided in the Supplementary Materials.

\subsection{State-of-the-Art Baselines}

\paragraph{Baselines.}
We compare DyaGes with two representative methods for dyadic conversational gesture generation on the Seamless Interaction dataset. \textbf{Audio2Photoreal~\citep{ng2024audio}} synthesizes conversational gestures from dyadic speech audio using a hybrid autoregressive and diffusion-based framework. It employs a VQ-based Transformer to predict low-frequency guide poses, followed by a diffusion model that generates detailed body and hand motions. \textbf{DyaDiT~\citep{peng2026dyadit}} adopts a multimodal diffusion Transformer conditioned on dyadic audio and optional social context, including relationship types and personality traits. It introduces Orthogonalization Cross-Attention (ORCA) to reduce interference between audio streams and a motion dictionary for style-aware gesture generation. \footnote{We also consider \textbf{DyaPlex~\citep{nagano2026dyaplex}}, a recent full-duplex speech-motion framework for dyadic interaction. However, as its implementation and pretrained model weights have not been publicly released, a reproducible quantitative comparison is currently infeasible.}

\section{Quantitative Objective Evaluations}

\paragraph{Evaluation Metrics.}
We evaluate the generated gestures using two groups of objective metrics: \textit{Monadic Metrics} and \textit{Dyadic Interaction Metrics}. For monadic evaluation, \textbf{Fr\'echet Gesture Distance (FGD)}~\cite{yoon2020speech} measures the distributional similarity between generated and ground-truth motions in a pretrained motion feature space, while \textbf{Diversity}~\cite{li2021audio2gestures} quantifies motion variability through the average $L_1$ distance between randomly sampled gesture sequences. \textbf{Beat Alignment (BA)}~\cite{li2021ai} evaluates speech-motion synchronization by measuring the temporal correspondence between acoustic beats and motion beats identified from local velocity minima of upper-body joints. These metrics are computed separately for Interlocutor 1 and Interlocutor 2. For dyadic evaluation, \textbf{Paired Fr\'echet Distance (P-FD)}\cite{ng2022learning} measures the distributional discrepancy between generated and ground-truth motion pairs of both interlocutors, assessing their joint motion statistics. Additionally, \textbf{User-Conditioning Gain ($\Delta_{\mathrm{User}}$)}\cite{nagano2026dyaplex} quantifies the contribution of partner-motion conditioning by comparing P-FD under matched and randomly shuffled partner motions, defined as $\Delta_{\mathrm{User}} = (\mathrm{P\text{-}FD}_{\mathrm{shuffled}}-\mathrm{P\text{-}FD}_{\mathrm{matched}})/\mathrm{P\text{-}FD}_{\mathrm{matched}}\times100\%$. 
A higher $\Delta_{\mathrm{User}}$ indicates greater sensitivity to the correspondence between the two generated motion streams.

\paragraph{Comparison with State-of-the-Art Methods}
Tab.~\ref{tab:quantitative_comparison} presents the quantitative comparison of DyaGes with representative baselines on monadic and dyadic gesture generation. Overall, DyaGes achieves the best performance among competing methods across all reported metrics. For monadic motion quality, our method obtains the lowest FGD scores of 0.363 and 0.358 for Interlocutor 1 and Interlocutor 2, respectively, indicating closer agreement with the ground-truth motion distributions. DyaGes also achieves diversity scores of 6.641 and 6.599, along with BA scores of 0.457 and 0.453, outperforming both baselines. Notably, our method produces motion diversity closer to the ground truth, whereas DyaDiT exhibits limited gesture variation and weaker speech-motion synchronization. These results demonstrate that DyaGes better preserves motion variability while generating realistic and speech-aligned gestures for both interlocutors.

For dyadic interaction, DyaGes achieves the lowest P-FD of 0.734, compared with 0.837 for Audio2PhotoReal and 9.297 for DyaDiT, indicating a closer match to the joint motion distribution of natural conversations. Furthermore, our method achieves a $\Delta_{\mathrm{User}}$ of +11.56\%, outperforming competing methods and suggesting stronger correspondence between the two generated motion streams. These results highlight the effectiveness of independent motion representations and interaction-aware conditioning in generating natural and coordinated dyadic gestures.

\begin{table}[t]
\centering
\caption{Quantitative comparison on the Seamless Interaction dataset. We report monadic metrics (BA, FGD, and Diversity) for both interlocutors and dyadic metrics (P-FD and $\Delta_{\mathrm{User}}$). GT serves as the reference baseline.}
\label{tab:quantitative_comparison}

\fontsize{8.5}{10}\selectfont
\setlength{\tabcolsep}{5pt}
\renewcommand{\arraystretch}{1.05}

\resizebox{\columnwidth}{!}{%
\begin{tabular}{@{}lcccccccc@{}}
\toprule
\multirow{2}{*}{\textbf{Method}}
& \multicolumn{3}{c}{\textbf{Interlocutor 1}}
& \multicolumn{3}{c}{\textbf{Interlocutor 2}}
& \multicolumn{2}{c}{\textbf{Dyadic}} \\
\cmidrule(lr){2-4}
\cmidrule(lr){5-7}
\cmidrule(l){8-9}

& BA $\uparrow$
& FGD $\downarrow$
& Div $\uparrow$
& BA $\uparrow$
& FGD $\downarrow$
& Div $\uparrow$
& P-FD $\downarrow$
& $\Delta_{\mathrm{User}}$ $\uparrow$ \\
\midrule

GT
& 0.556 & -- & 7.996
& 0.556 & -- & 7.996
& -- & -- \\

\midrule

Audio2PhotoReal
& 0.331 & 0.449 & 4.766
& 0.312 & 0.438 & 5.025
& 0.837 & +0.26\% \\

DyaDiT
& 0.116 & 4.927 & 2.755
& 0.136 & 4.105 & 2.759
& 9.297 & 0\% \\

\midrule

\textbf{Ours}
& \textcolor{blue}{\underline{\textbf{0.457}}}
& \textcolor{blue}{\underline{\textbf{0.363}}}
& \textcolor{blue}{\underline{\textbf{6.641}}}
& \textcolor{blue}{\underline{\textbf{0.453}}}
& \textcolor{blue}{\underline{\textbf{0.358}}}
& \textcolor{blue}{\underline{\textbf{6.599}}}
& \textcolor{blue}{\underline{\textbf{0.734}}}
& \textcolor{blue}{\underline{\textbf{+11.56\%}}} \\

\bottomrule
\end{tabular}%
}
\end{table}

\paragraph{Ablation Study}

We conduct ablation experiments to assess the contributions of individual components in DyaGes, as summarized in Tab.~\ref{tab:ablation}. The following variants are considered:

\begin{itemize}
    \item \textbf{Shared RVQ-VAE} adopts a single motion tokenizer for both interlocutor motion streams instead of two independently trained RVQ-VAEs.

    \item \textbf{w/o Interaction Fusion} removes the interaction-aware fusion module while retaining audio conditioning from both interlocutors.

    \item \textbf{Single Cross-Attention} simplifies the dual cross-attention mechanism to a single layer conditioned on concatenated dyadic audio features.

    \item \textbf{w/o Style Conditioning} excludes style motion references from both interlocutors.

    \item \textbf{w/o RoPE} omits rotary positional embeddings from the attention operations.

    \item \textbf{w/o Depth-wise RVQ} predicts continuous motion latents directly, without autoregressive modeling across residual quantization levels.
\end{itemize}

Sharing the RVQ-VAE degrades motion quality for both interlocutors, with a larger FGD increase for Interlocutor 2, highlighting the benefits of independently learned motion representations. Removing interaction-aware fusion or replacing it with a single cross-attention layer leads to worse FGD and P-FD, demonstrating the benefits of explicitly modeling complementary acoustic information. Without style conditioning, motion diversity decreases despite slightly improved beat alignment, suggesting that style references primarily contribute to expressive motion variation. Removing RoPE weakens speech-motion synchronization, emphasizing the importance of temporal positional information. Finally, replacing depth-wise RVQ generation with direct latent regression leads to the largest degradation in FGD and P-FD, confirming the benefits of modeling dependencies across residual quantization levels. Overall, these findings support the effectiveness of the proposed components for dyadic gesture generation.

\begin{table}[t]
\centering

\caption{Ablation studies of key DyaGes components on the Seamless Interaction dataset, evaluated using monadic metrics (BA, FGD, and Diversity) and dyadic metrics (P-FD and $\Delta_{\mathrm{User}}$). Arrows indicate the preferred direction of improvement.}

\label{tab:ablation}

\fontsize{8}{10}\selectfont
\setlength{\tabcolsep}{3pt}
\renewcommand{\arraystretch}{1.15}

\resizebox{\columnwidth}{!}{
\begin{tabular}{@{}l*{3}{c}*{3}{c}*{2}{c}@{}}
\toprule

\multirow{2}{*}{\textbf{Ablation Setting}}
& \multicolumn{3}{c}{\textbf{Interlocutor 1}}
& \multicolumn{3}{c}{\textbf{Interlocutor 2}}
& \multicolumn{2}{c}{\textbf{Dyadic}} \\
\cmidrule(lr){2-4}
\cmidrule(lr){5-7}
\cmidrule(l){8-9}

& BA $\uparrow$
& FGD $\downarrow$
& Div $\uparrow$
& BA $\uparrow$
& FGD $\downarrow$
& Div $\uparrow$
& P-FD $\downarrow$
& $\Delta_{\mathrm{User}}$ $\uparrow$ \\
\midrule

Shared RVQ-VAE
& 0.434 & 0.451 & 6.035
& 0.419 & 0.473 & 5.831
& 0.984 & +9.23\% \\

w/o Interaction Fusion
& 0.410 & 0.458 & 5.985
& 0.402 & 0.462 & 5.853
& 0.972 & +1.95\% \\

Single Cross-Attention
& 0.412 & 0.431 & 6.113
& 0.418 & 0.442 & 5.982
& 0.925 & +5.62\% \\

w/o Style Conditioning
& \textcolor{blue}{\underline{0.463}} & 0.426 & 5.718
& \textcolor{blue}{\underline{0.458}} & 0.433 & 5.603
& 0.873 & +9.14\% \\

w/o RoPE
& 0.420 & 0.393 & 6.502
& 0.424 & 0.389 & 6.406
& 0.817 & +9.86\% \\

w/o Depth-wise RVQ
& 0.441 & 0.486 & 5.894
& 0.438 & 0.503 & 5.742
& 1.062 & +8.35\% \\

\midrule

\textbf{Full Model}
& 0.457
& \textcolor{blue}{\underline{0.363}}
& \textcolor{blue}{\underline{6.641}}
& 0.453
& \textcolor{blue}{\underline{0.358}}
& \textcolor{blue}{\underline{6.599}}
& \textcolor{blue}{\underline{0.734}}
& \textcolor{blue}{\underline{+11.56\%}} \\

\bottomrule
\end{tabular}
}
\end{table}

\begin{figure*}[t]
    \centering
        \includegraphics[width=0.6\textwidth]{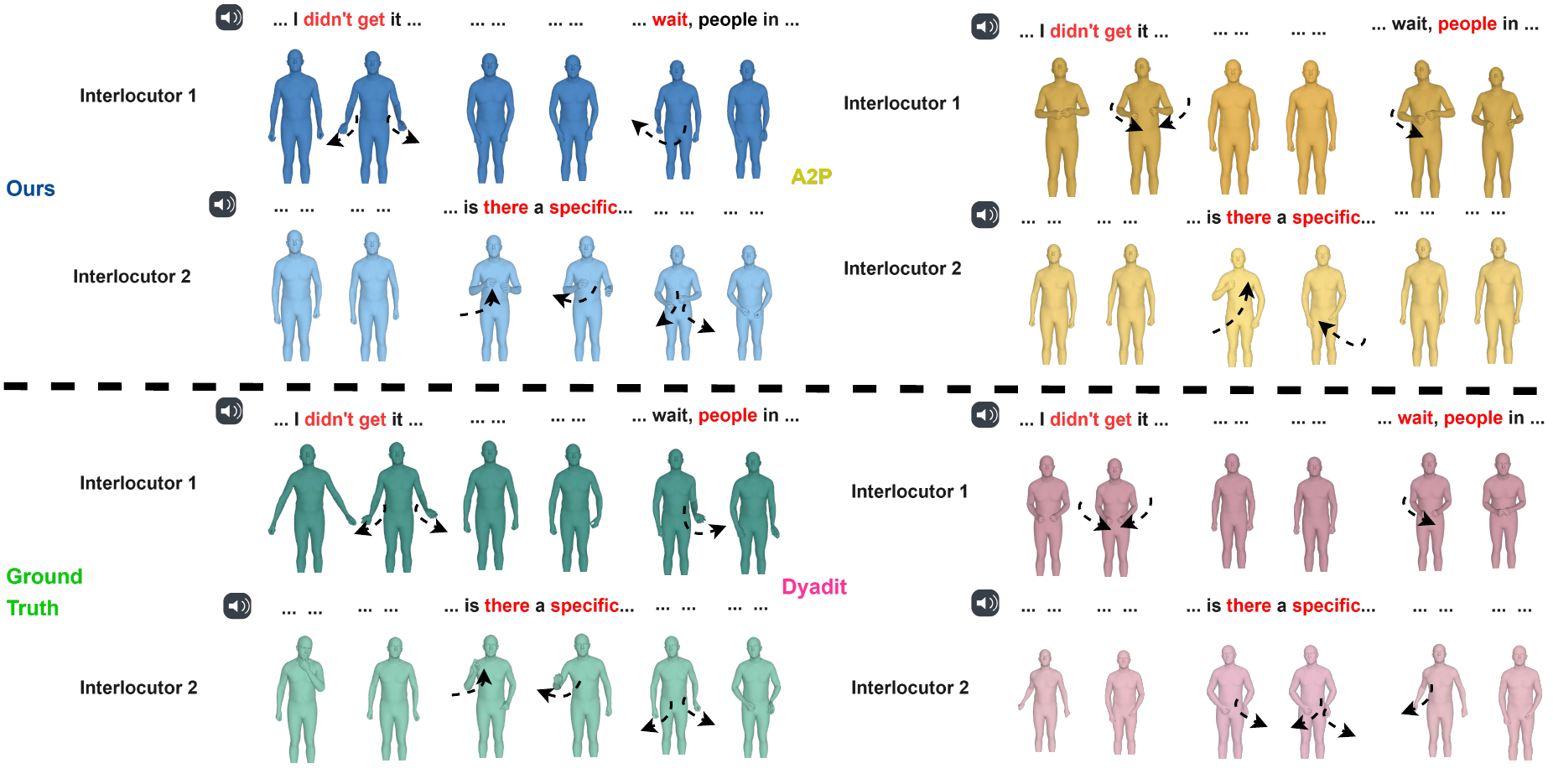}
    \caption{\textbf{Qualitative comparison of dyadic gesture generation.} Comparison of DyaGes (Ours), Audio2PhotoReal (A2P), DyaDiT, and ground truth across conversational segments. DyaGes produces expressive, speech-aligned gestures for both interlocutors while capturing changes in gesture activity and interpersonal coordination throughout the conversation.}

    \label{fig:4}
\end{figure*}

\begin{figure}
    \centering
    \begin{subfigure}{\linewidth}
        \centering
        \includegraphics[width=\linewidth]{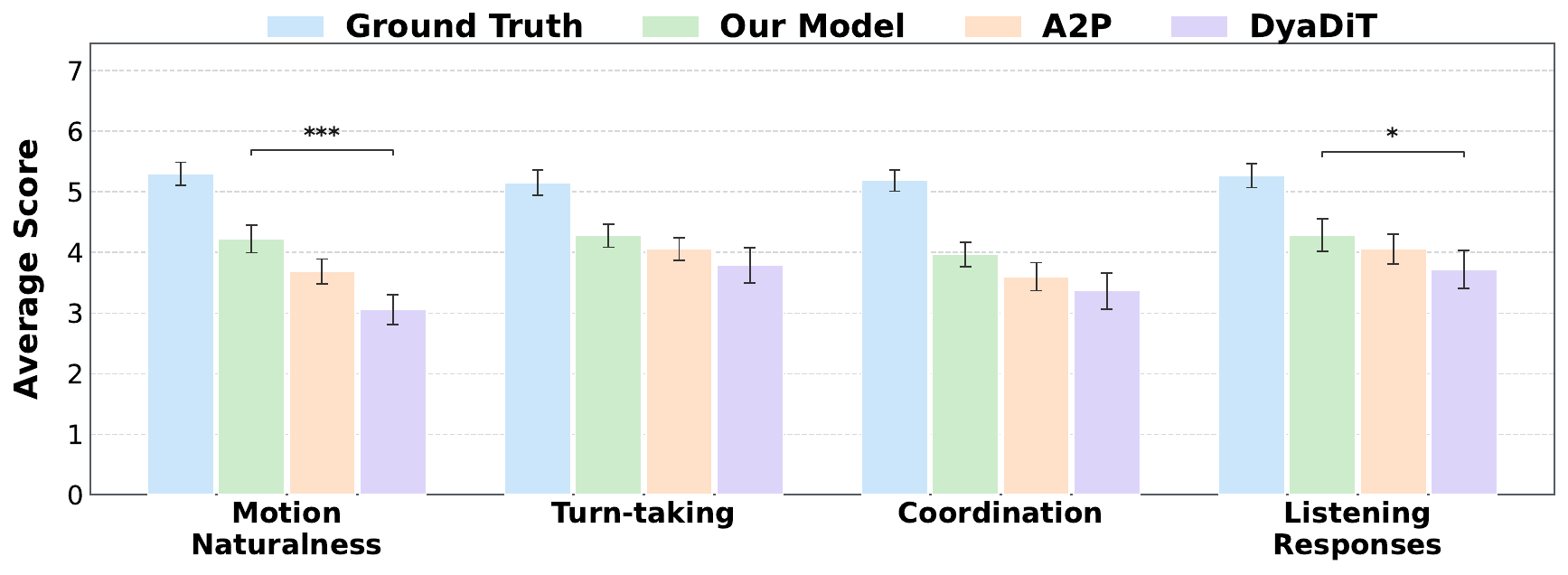}
        \label{fig:user_dyadic}
    \end{subfigure}
    \vspace{-2pt}
    \begin{subfigure}{\linewidth}
        \centering
        \includegraphics[width=\linewidth]{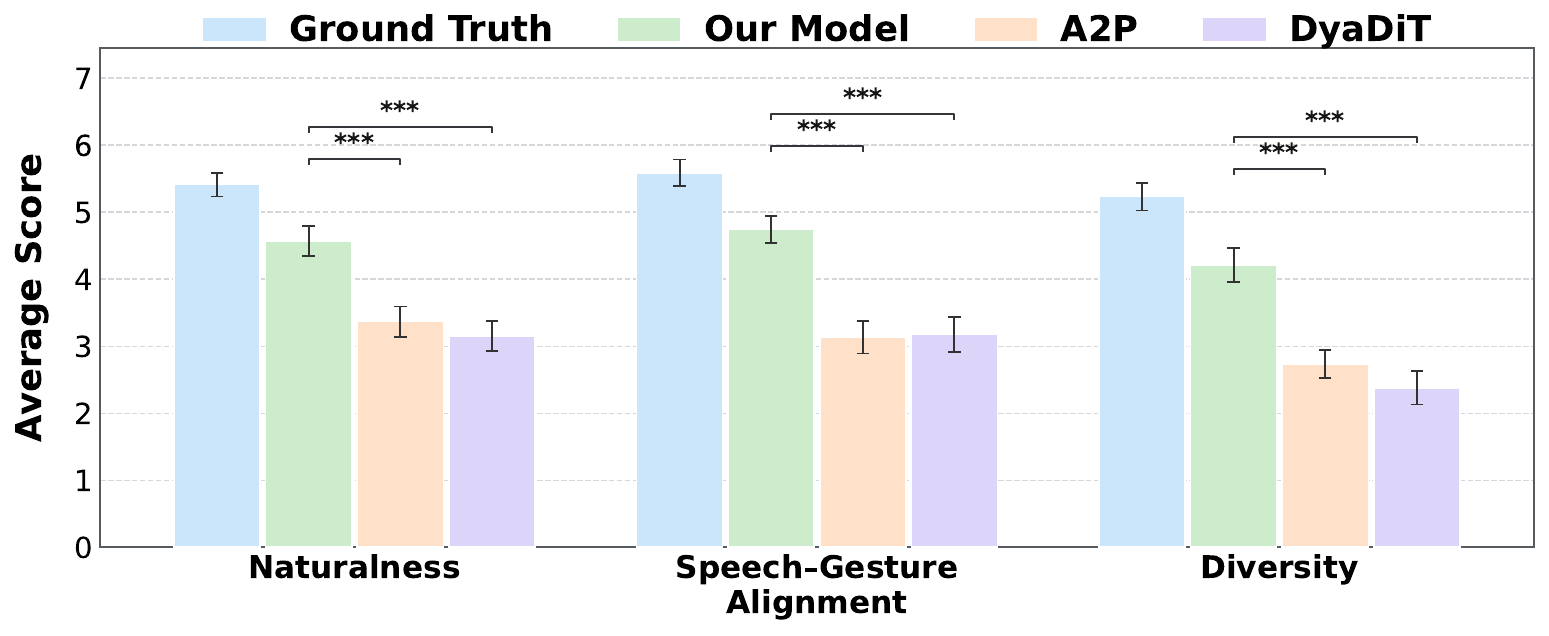}
        \label{fig:user_interlocutor_1}
    \end{subfigure}
    \vspace{-2pt}
    \begin{subfigure}{\linewidth}
        \centering
        \includegraphics[width=\linewidth]{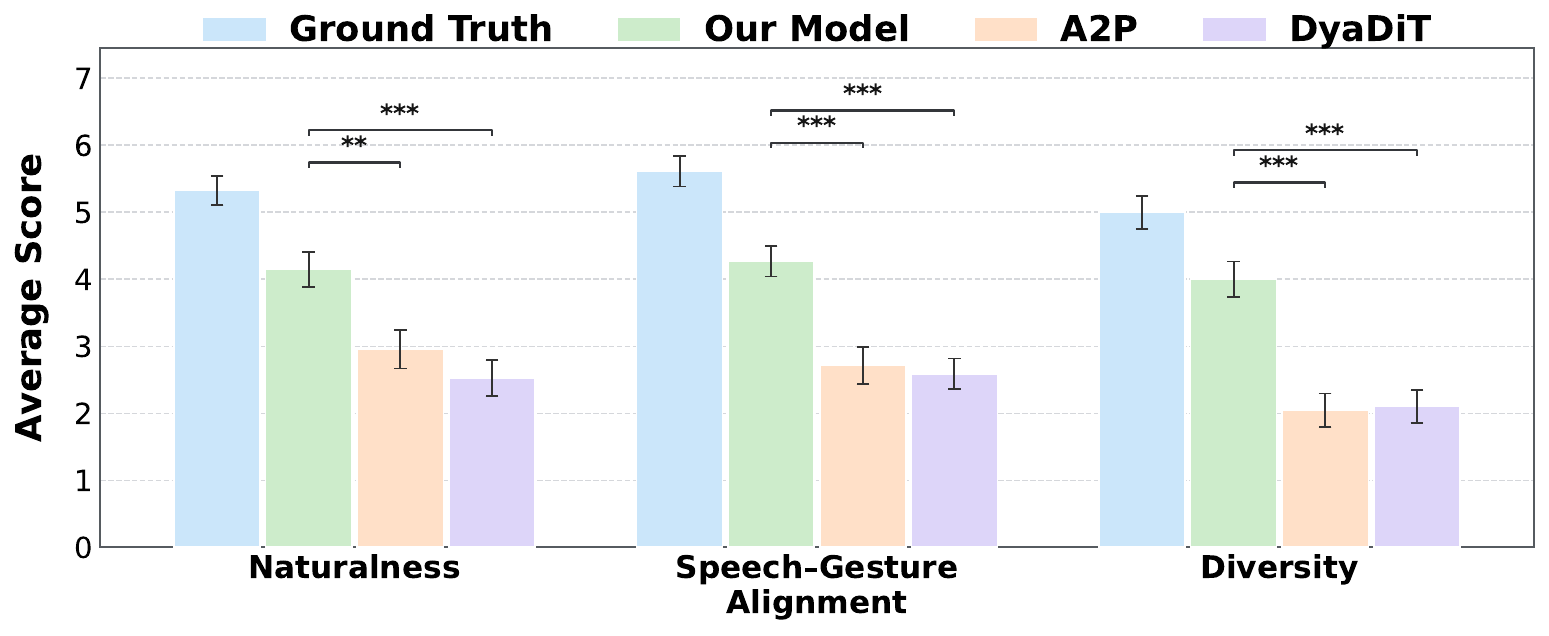}
        \label{fig:user_interlocutor_2}
    \end{subfigure}
    \caption{\textbf{Perceptual user study.} Comparison of GT, A2P, DyaDiT, and Ours for dyadic interaction (top), Interlocutor 1 (middle), and Interlocutor 2 (bottom). Significance is assessed using two-sided paired Wilcoxon signed-rank tests with Holm--Bonferroni correction ($^{*}p<0.05$, $^{**}p<0.01$, $^{***}p<0.001$).}

    \label{fig:user_study}
\end{figure}

\section{Qualitative \& Perception Evaluations}

\paragraph{Qualitative Comparisons}
Fig.~\ref{fig:4} presents qualitative comparisons of dyadic gesture generation across different methods, illustrating variations in the gestures of Interlocutor 1 and Interlocutor '' I didn't get it,'' our method generates outward arm gestures for Interlocutor 1, while Interlocutor 2 maintains a relatively neutral posture, closely resembling the ground truth. When Interlocutor 2 says ''is there a specific,'' our model produces expressive hand gestures for Interlocutor 2 while Interlocutor 1 remains relatively still. When Interlocutor 1 says ''wait, people in,'' DyaGes captures the renewed gesture activity of Interlocutor 1. These variations closely follow the ground-truth motion patterns of both interlocutors throughout the conversation. A2P produces relatively constrained and repetitive arm movements, particularly for Interlocutor 1, while DyaDiT shows limited gesture variation across these segments and less pronounced responses to conversational changes. Compared with these baselines, our method better captures the individual gesture dynamics of both interlocutors and their coordination during the conversation. Additional qualitative analysis videos and demonstrations are provided in the supplementary material.

\paragraph{User Study}
Inspired by the evaluation protocol of the GENEA Challenge~\cite{nagy2026genea} and \cite{milkin2026perceptually}, we conducted a perceptual user study using 30--35-second video clips from the Seamless Interaction dataset. Thirty participants were recruited through Prolific, with an average age of $30 \pm 10$ years and a male-to-female ratio of approximately 2:1. Each participant evaluated 36 videos featuring ground-truth motions, Audio2PhotoReal (A2P), DyaDiT, and our method through Qualtrics. The study comprised three sections: dyadic interaction, Interlocutor 1, and Interlocutor 2. For dyadic interaction, participants rated joint motion naturalness, turn-taking, interpersonal coordination, and listening responsiveness, while individual interlocutor evaluations assessed motion naturalness, speech--gesture alignment during speaking intervals, and motion diversity. All videos were rated on a seven-point Likert scale, with four motion sequences corresponding to the same conversational segment presented in randomized order to minimize bias. Participants were required to watch all four video versions of each conversational segment before providing their ratings, with the option to replay videos as needed. Practice trials and attention checks were included to ensure response reliability. As shown in Fig.~\ref{fig:user_study}, ground-truth motions received the highest average ratings across all criteria, while our method consistently achieved the highest average scores among the generated motions. In dyadic evaluation, our method achieved higher average ratings than both baselines across all criteria, with significant improvements over DyaDiT in motion naturalness and listening responsiveness. For individual interlocutor evaluations, our method significantly outperformed both A2P and DyaDiT across all criteria, demonstrating improvements in motion naturalness, speech--gesture alignment, and diversity. Statistical significance was assessed using paired Wilcoxon signed-rank tests\cite{woolson2007wilcoxon} with Holm--Bonferroni correction. These results suggest that our approach generates more natural, expressive, and speech-aligned gestures while enhancing the perceptual quality of dyadic interactions. Further details of the study are provided in the supplementary material.

\section{Conclusion}
\label{sec:Conclusion}

We present DyaGes, a unified two-stage framework for generating coordinated holistic hand-body gestures for both interlocutors from conversational audio and style motion references. Our framework first learns separate motion representations through two independently trained RVQ-VAEs to preserve individual motion characteristics. We then develop a shared dyadic Transformer with an interaction-aware fusion module that integrates complementary interlocutor-ordered acoustic contexts through successive cross-attention operations, alongside style motion conditioning. Furthermore, a depth-wise autoregressive RVQ generation mechanism captures fine-grained motion details by modeling dependencies across residual quantization levels while predicting temporal positions within each level in parallel. Differentiable codebook expectations form continuous motion latents, which are decoded into both motion streams by frozen decoders. Extensive experiments and a perceptual user study on the Seamless Interaction dataset demonstrate improvements in motion realism, speech-motion alignment, gesture diversity, and dyadic interaction quality over representative baselines.


\section{LLM Usage Statement}
We used LLM tools for language editing, primarily to improve the manuscript's grammar, readability, and clarity.
{
    \small
    \bibliographystyle{ieeenat_fullname}
    \bibliography{main}
}
\clearpage
\setcounter{page}{1}
\maketitlesupplementary

\section{Implementation Details }
\label{sec:Implementation Details}

\begin{figure*}[t]
    \centering

    \begin{minipage}[t]{0.48\textwidth}
        \centering
        \includegraphics[width=\linewidth,height=0.33\textheight,keepaspectratio]{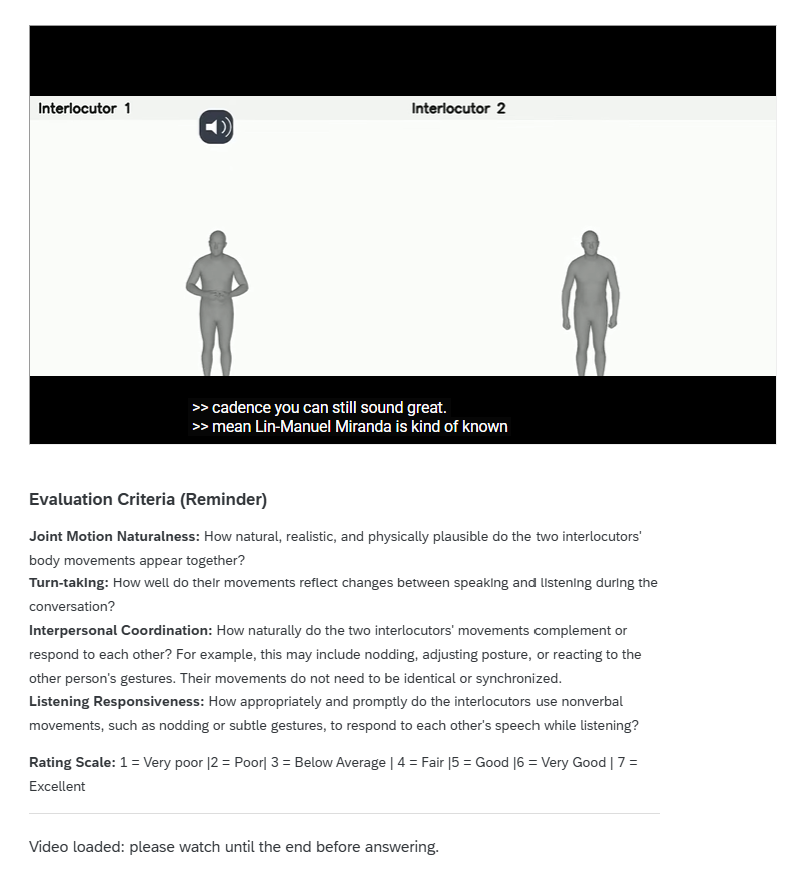}
        \par\small (a) Dyadic interaction: Before video completion
    \end{minipage}
    \hfill
    \begin{minipage}[t]{0.48\textwidth}
        \centering
        \includegraphics[width=\linewidth,height=0.33\textheight,keepaspectratio]{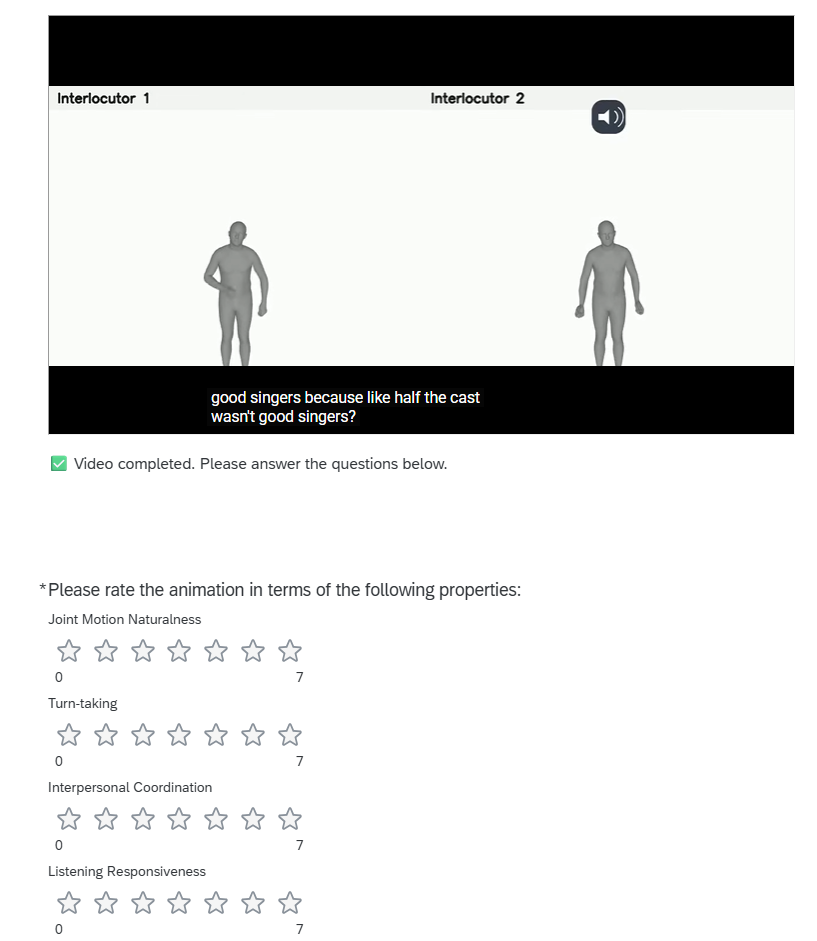}
        \par\small (b) Dyadic interaction: Rating interface
    \end{minipage}

    \vspace{6pt}

    \begin{minipage}[t]{0.48\textwidth}
        \centering
        \includegraphics[width=\linewidth,height=0.33\textheight,keepaspectratio]{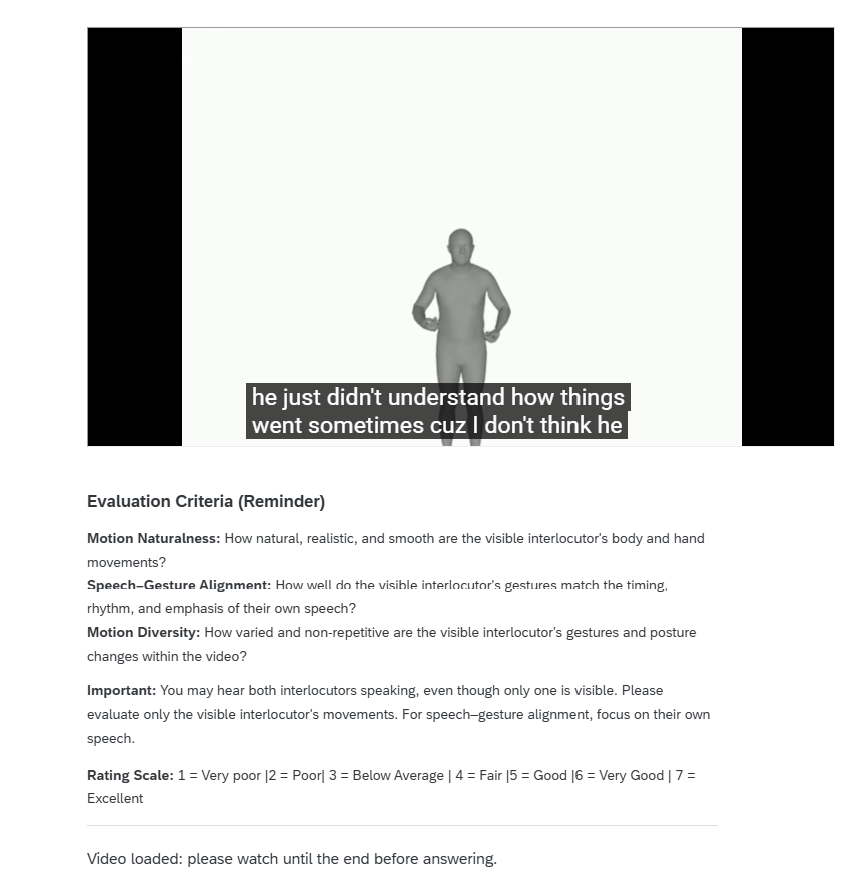}
        \par\small (c) Individual evaluation: Before video completion
    \end{minipage}
    \hfill
    \begin{minipage}[t]{0.48\textwidth}
        \centering
        \includegraphics[width=\linewidth,height=0.33\textheight,keepaspectratio]{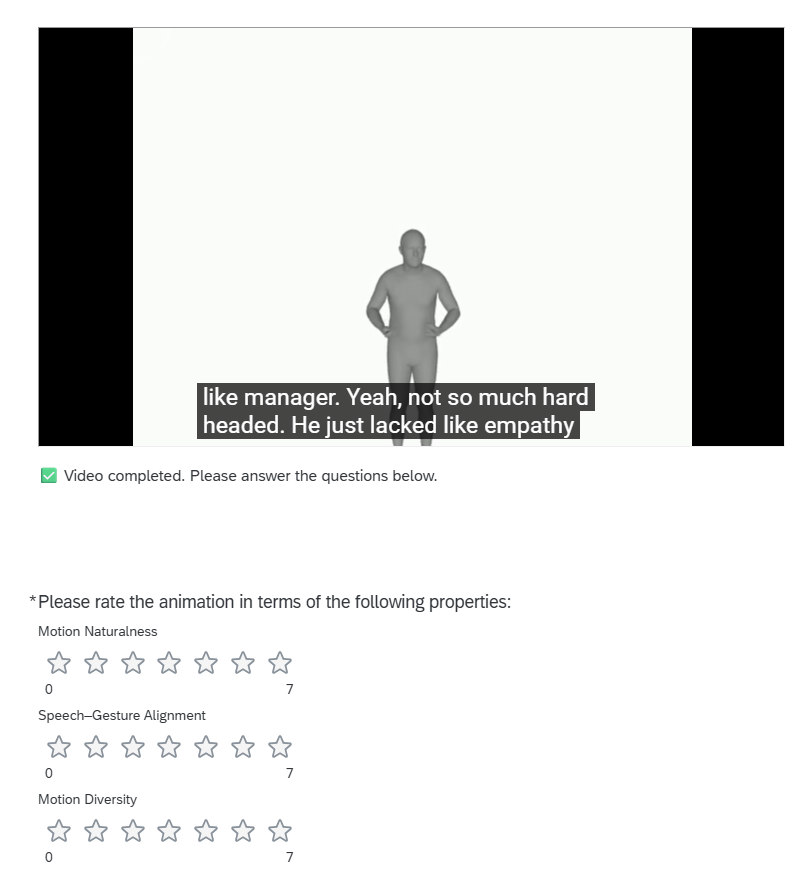}
        \par\small (d) Individual evaluation: Rating interface
    \end{minipage}

    \caption{\textbf{User study questionnaire interface.}
    Representative Qualtrics interfaces for dyadic interaction (top) and individual interlocutor evaluation (bottom). Before video completion (a, c), participants view the animation and evaluation criteria. After video completion (b, d), the corresponding rating questions become available on a seven-point scale.}
    \label{fig:study_interface}
\end{figure*}

\paragraph{Training Details.}

We implement DyaGes in PyTorch and train the two stages separately. In Stage 1, the two interlocutor-specific RVQ-VAEs are trained independently, each on a node equipped with 4 x NVIDIA A100 40GB GPUs for 800 epochs, taking approximately one week per model. In Stage 2, the unified dyadic generator is trained on a single GPU node for another 800 epochs, taking approximately one week. We sample motion sequences at 30 FPS, with each frame represented by 43 joints in 6D rotation representation \cite{zhou2019continuity}, yielding a 258-dimensional motion representation. The two RVQ-VAEs are trained independently for Interlocutor 1 and Interlocutor 2 and remain frozen during Stage-2 training.

For the dyadic generator, we use motion windows of 64 frames and a batch size of 64. The model is optimized using AdamW with an initial learning rate of $3\times10^{-4}$ and a weight decay of 0.01. We apply a 5-epoch linear warmup followed by cosine learning-rate decay, with gradient clipping at a maximum norm of 1.0. During training, acoustic and style motion conditioning are independently dropped with a probability of 0.1, while preceding RVQ indices are randomly corrupted with a maximum ratio of 0.3. The generator is supervised using the mean squared error between predicted continuous motion latents and their corresponding frozen Stage-1 quantized representations.

\paragraph{Stage 1: Independent Interlocutor-specific Motion Representation Learning}
We employ two independently trained RVQ-VAEs to learn separate motion representations for the two interlocutors. Each RVQ-VAE uses a temporal convolutional encoder consisting of two strided Conv1d layers with kernel size 4 and stride 2, followed by a Conv1d layer with kernel size 3. LeakyReLU activations are applied between convolutional layers. The encoder reduces the temporal resolution by a factor of 4, mapping an input motion sequence of length $T$ to $T/4$ latent tokens.

Residual vector quantization progressively discretizes the encoded motion features across four quantization levels. The quantizer employs exponential moving average codebook updates with a decay rate of 0.99 and K-means initialization. The motion decoder consists of temporal convolutional layers and two linear upsampling blocks, each doubling the temporal resolution. Each upsampling block is followed by Conv1d layers and LeakyReLU activations to reconstruct the original 258-dimensional motion sequence. The two RVQ-VAEs are optimized independently using reconstruction, velocity, and vector quantization losses.

\paragraph{Stage 2: Unified Interaction-Aware Dyadic Gesture Generator.}
The shared dyadic Transformer consists of 8 layers with an embedding dimension of 768 and 12 attention heads. Each layer contains causal self-attention, two successive audio cross-attention operations, and a feed-forward network with a hidden dimension of 3072. Rotary positional embeddings (RoPE) are applied to the attention queries and keys to incorporate temporal positional information. The two interlocutor-specific motion representations are projected into the shared Transformer embedding space, while acoustic features from both interlocutors are integrated through the interaction-aware fusion module.

For depth-wise RVQ generation, the Transformer uses learnable RVQ-level embeddings and an attention mask that restricts access to future quantization levels while allowing temporal positions within each level to attend to one another. A prediction head, consisting of LayerNorm and a linear projection, predicts codebook logits at each quantization depth. Generation starts from learnable queries at the first RVQ level, with subsequent levels conditioned on accumulated residual embeddings. We use a softmax temperature of $\tau=1.0$ to compute differentiable codebook expectations, which are accumulated into continuous motion latents and decoded into both motion streams by the corresponding frozen decoders.

\section{Qualitative Videos}
\label{sec:qualitative_videos}

We provide a narrated video presenting an overview of DyaGes, its key components, and qualitative comparisons with existing methods. In addition, we include supplementary demonstration videos featuring more generated dyadic gesture sequences across diverse conversational segments. These examples further illustrate the motion quality, speech-gesture alignment, and interpersonal coordination of both interlocutors.

\section{User Study}
\label{sec:User Study}

We conducted a perceptual user study through Qualtrics with participants recruited via Prolific. After excluding 10 invalid responses, 30 participants were retained for the final analysis. The questionnaire comprised three parts: (I) Dyadic Interaction, (II) Interlocutor 1, and (III) Interlocutor 2. Each part contained three sets of four videos comparing GT, A2P, DyaDiT, and Ours, resulting in 36 evaluated videos per participant. Dyadic interaction was assessed using joint motion naturalness, turn-taking, interpersonal coordination, and listening responsiveness, while individual evaluations considered motion naturalness, speech--gesture alignment, and motion diversity. All criteria were rated on a seven-point scale. Participants were required to watch all four videos within each set before providing their ratings, with replay permitted. As illustrated in Fig.~\ref{fig:study_interface}, the interface displayed the evaluation criteria before video completion and presented the corresponding rating questions afterward. Both interlocutors were shown in the dyadic evaluation, whereas only one was visible in each individual evaluation, with the original conversational audio retained.

\section{Limitations and Future Work}

Despite its effectiveness in dyadic gesture generation, DyaGes has several limitations that suggest directions for future research. First, our framework focuses on holistic hand-body motion generation without explicitly modeling facial movements and expressions, which play an important role in natural interpersonal communication. Second, the current framework does not explicitly model interactions with surrounding objects or environmental constraints, limiting its applicability to situated conversations involving physical interactions. Future work will explore joint face-body motion generation and environment-aware motion synthesis to support more natural and contextually grounded dyadic interactions.


\end{document}